\documentclass[conference]{IEEEtran}
\usepackage[
    letterpaper,
    left=0.75in,
    right=0.75in,
    top=0.75in,
    bottom=0.75in
]{geometry}
\usepackage{float}

\usepackage{amsmath, amssymb, amsthm}
\usepackage{mathtools}
\usepackage{graphicx}
\usepackage{algorithm}
\usepackage{algpseudocode}
\usepackage{cite}
\usepackage{tikz}
\usetikzlibrary{arrows.meta, positioning}

\newtheorem{theorem}{Theorem}[section]
\newtheorem{proposition}[theorem]{Proposition}
\newtheorem{lemma}[theorem]{Lemma}
\newtheorem{corollary}[theorem]{Corollary}

\theoremstyle{definition}
\newtheorem{definition}[theorem]{Definition}
\newtheorem{assumption}[theorem]{Assumption}
\theoremstyle{remark}

\newcommand{\untilOp}[1][]{\mathbf{U}_{#1}}

\newcommand{\EvOp}[1][]{\mathbf{F}_{#1}}

\title{\vspace{4mm}Actor-Critic Neural Control Barrier Functions for\\
Metric Temporal Logic Tasks}

\author{Shubham Sanjeev Kolhe and Jie Fu\thanks{Shubham Sanjeev Kolhe and Jie Fu are with the Department of Electrical
and Computer Engineering, University of Florida, Gainesville, FL,
USA Email:\{shubham.kolhe,  fujie\}@ufl.edu}}

\begin{document}
\bstctlcite{IEEEexample:BSTcontrol}

\maketitle

\begin{abstract}
Recent works have developed control barrier function (CBF) based methods for enforcing safety and temporal constraints in robotic systems. However, synthesizing feedback controllers for nonlinear systems under metric temporal logic specifications remains challenging, due to the stringent timing requirements in metric temporal logic. The problem is especially difficult when both the controller and the certificate for satisfying the formula must be learned from data. In this paper, we propose an Actor-Critic Neural Control Barrier Function (AC-CBF) framework for jointly learning feedback policies and neural CBF certificates that satisfy a subclass of metric temporal logic tasks. We focus on specifications involving the bounded Until operator, where state constraints must be maintained until performance conditions are achieved before a prescribed deadlines,
  for example, the system must stay in region A during time  until region B is reached within a specific time frame. 
By leveraging the recursive property of the Until operator, we propose a new learning algorithm for a neural barrier critic   using a Bellman-style target induced by the logical semantics of the specification. The actor is then optimized to satisfy a discrete-time control barrier condition through the learned critic.  We then extend the learning framework to disjunction of metric temporal logic formulas with bounded until operators. Simulation results on holonomic and non-holonomic robotic navigation tasks show that the learned policies satisfy time-constrained goal-reaching objectives while avoiding obstacles. We further visualize the learned barrier functions to illustrate the time-dependent reachability structure captured by the critic.
\end{abstract}


\section{Introduction}
\label{sec:intro}

Autonomous robotic systems must often satisfy safety, timing, and
goal-reaching requirements simultaneously. For example, a robot may need
to avoid obstacles until it reaches a target within a prescribed time
window, or complete at least one of several alternative tasks before its
deadline. Temporal logics such as Metric Interval Temporal Logic (MITL)
and Signal Temporal Logic (STL) provide formal languages for expressing
these requirements through ordering, deadlines, invariance, and
reachability constraints~\cite{alur1994theory,maler2004monitoring}.
Meeting such specifications requires more than maintaining safety: a
robot can remain collision-free while losing the ability to reach its
goal on time. A controller must therefore account for both the current
state and the time remaining to complete the task. Learning such a
feedback controller together with a certificate of task satisfaction is
the central problem studied herein.

Control barrier functions (CBFs) enforce safety by certifying forward
invariance of a safe set and constraining the control input
accordingly~\cite{ames2019cbf}. They have been used in safety filters and
safe reinforcement learning (RL) to shield policies, guide exploration,
and impose safety constraints during
training~\cite{kushwaha2026safe_rl_review,cheng2019endtoend}.
Actor-critic methods also incorporate barrier or Lyapunov constraints to
jointly learn feedback policies and safety or stability
certificates~\cite{zhao2023blac,xie2025cac}. Neural certificates provide
expressive representations for these functions~\cite{dawson2023safe},
with neural CBFs applied to navigation, multi-agent control, and systems
with input constraints~\cite{qin2021learning,so2024train,harms2024neural}.
However, a barrier that certifies only membership in a time-invariant
safe set does not by itself establish that a goal can be reached within
a specified time window. For timed tasks, the certificate must also
capture how the ability to complete the task changes with time.

Existing temporal-logic control methods address this requirement in
different ways. For STL specifications, time-varying CBFs encode temporal
requirements as constraints in quadratic-programming (QP)
controllers~\cite{lindemann2019cbf,lindemann2020barrier}. These
constructions connect temporal logic to barrier certificates, but rely
on system models and analytically constructed time-varying barriers.
Several RL methods for temporal-logic tasks use specification-dependent
rewards or robustness-based learning
objectives~\cite{aksaray2016qlearning,balakrishnan2019structured,muniraj2020mitl,
li2024mitl}. Optimizing such an objective does not, by itself, produce a
barrier certificate whose associated control condition can guide the
policy. Beyond cumulative-reward formulations, Hsu et al.~\cite{hsu2021reachavoid}
derive a discounted reach-avoid Bellman backup for learning value
functions that encode joint safety and goal-reaching objectives, with
their Q-learning implementation operating over a finite, discretized
action space. Our work investigates an actor-critic formulation for
bounded-Until MITL tasks in which a time-dependent barrier critic certifies
a continuous-action policy through a discrete-time CBF condition.

Specifically, 
we develop an actor-critic neural CBF framework for a fragment of MITL
consisting of bounded-Until tasks and disjunctions of such tasks. A
bounded-Until task requires a continuation condition to hold until a
terminal condition is met within a specified time interval. Our key
idea is to use the recursive semantics of Until to define the critic's
learning target. After encoding the timing constraints as clock
predicates, the task takes the form $\varphi_1\untilOp\varphi_2$ over
the augmented state $(x_k,\nu_k)$, where $\nu_k$ is elapsed time. Its
expansion law is
\[
    \varphi_1\untilOp\varphi_2
    \equiv
    \varphi_2
    \lor
    \bigl(
        \varphi_1
        \land
        \bigcirc(\varphi_1\untilOp\varphi_2)
    \bigr),
\]
where $\bigcirc$ denotes the next-time operator. Together with a terminal
boundary condition at the deadline, this recursion induces a
Bellman-style target for the neural barrier critic
$b_\theta(x_k,\nu_k)$. The critic approximates a recursive Until barrier
whose sign encodes task satisfaction under the conditions established
in our analysis. The actor is trained by penalizing violations of the
discrete-time CBF condition induced by the critic. Thus, the formula
defines the critic's recursive target without a separate reward
function, and the learned actor produces bounded control inputs without
solving a CBF-QP at runtime. For disjunctive tasks, each branch has its
own actor-critic pair, and a branch-selection mechanism (the OR manager)
uses the learned critic values to choose among active branches.

\paragraph*{Contributions}
This paper makes the following contributions:
\begin{enumerate}
    \item We derive a recursive barrier construction for the bounded
    MITL Until operator and use it to define a Bellman style neural network
    critic target directly from the MITL logical semantics.

    \item We develop an actor-critic neural CBF framework that jointly
    learns a time dependent barrier function and a bounded feedback/control policy.
    Critic training combines the recursive target with terminal-boundary,
    initialization-margin, and success/failure sign constraints while actor
    training penalizes violations of the induced discrete CBF condition.

    \item We extend the framework to disjunctive bounded-Until
    specifications through separate actor-critic pairs and a manager
    that selects among active branches using their critic values.

    \item We evaluate the framework on non holonomic  dubins car dynamics, navigation with
    timed goal reaching, obstacle avoidance, and disjunctive task
    requirements, and visualize the learned time-dependent barriers.
\end{enumerate}

\paragraph*{Organization}
Section~\ref{sec:prelim} presents the system dynamics, MITL semantics,
and problem formulation. Section~\ref{sec:barrier} develops the
discrete-time barrier construction for the bounded Until operator.
Section~\ref{sec:actor_critic} presents the actor-critic training
framework, and Section~\ref{sec:disjunctive} extends it to disjunctive
specifications. Section~\ref{sec:simulations} reports the simulation
results, and Section~\ref{sec:conclusion} concludes the paper.

\section{Preliminaries}
\label{sec:prelim}

\subsection{Discrete-Time Sampled Dynamics}
We consider a discrete-time dynamical system
\begin{equation}
    \label{eq:state_dynamics}
    x_{k+1} = F_{\Delta t}(x_k, u_k),
    \qquad x_k \in X \subseteq \mathbb{R}^n,\quad u_k \in \mathcal{U} \subseteq \mathbb{R}^m,
\end{equation}
where $k\in\mathbb N_0$ is the sampling index, $x_k$ is the state,
and $u_k$ is the control input. Here, $X$ is the state domain,
$\mathcal U$ is the admissible input set, and $n$ and $m$ are the
state and input dimensions. The one-step transition map
$F_{\Delta t}:X\times\mathcal U\to X$ uses a sampling period
$\Delta t>0$, we assume that $X$ contains all successor states for
admissible state-input pairs.

For a continuous-time system $\dot x=f(x,u)$ with $t_k=k\Delta t$,  the forward-Euler approximation is $F_{\Delta t}(x,u)=x+\Delta t\,f(x,u)$,
the barrier construction applies equally to other one-step
discretizations~\cite{hairer1993}.

The task starts at $t_0=0$. We augment the state with an elapsed-time
clock $\nu_k=t_k$, so that
\[
    \nu_{k+1}=\nu_k+\Delta t,\qquad \nu_0=0.
\]
The augmented state is $(x_k,\nu_k)$. We denote a sampled state
trajectory by $\mathbf x=(x_0,x_1,\ldots)$ and the clock grid by
$\mathcal T_{\Delta t}=\{k\Delta t:k\in\mathbb N_0\}$.

\subsection{Metric Interval Temporal Logic with Discrete-Time Semantics}
Let $\mu$ be an atomic proposition associated with a continuously
differentiable predicate function $h_\mu:\mathbb R^n\to\mathbb R$.
Its truth value at a state $x\in X$ is
\begin{equation}
    \mu(x)=
    \begin{cases}
        \top, & h_\mu(x)\ge0,\\
        \bot, & h_\mu(x)<0,
    \end{cases}
\end{equation}
where $\top$ and $\bot$ denote the Boolean values true and false.
We consider the following fragment of Metric Interval Temporal Logic
(MITL), with state formulas formed from closed atomic predicates:
\begin{subequations}\label{eq:mitl-fragment}
\begin{align}
    \psi &::= \top \mid \mu \mid \psi\land\psi \mid \psi\lor\psi,
        \label{eq:mitl-state-formula}\\
    \varphi &::= \psi_1\,\untilOp[{[\underline T,\overline T]}]\psi_2,
        \label{eq:mitl-temporal-formula}\\
    \Phi &::= \bigvee_{\ell=1}^{N_\varphi}\varphi_\ell.
        \label{eq:mitl-task-formula}
\end{align}
\end{subequations}
Here, $\psi_1$ and $\psi_2$ are state formulas, $\varphi_\ell$ is
an until branch, and $N_\varphi\ge1$ is the number of branches.
The temporal bounds are measured in the same units as $\Delta t$ and
satisfy $0\le\underline T<\overline T<\infty$. We assume that both
bounds belong to $\mathcal T_{\Delta t}$, so each deadline coincides
with a sampling instant. 

We write $(\mathbf x,k)\models\psi$ when trajectory $\mathbf x$
satisfies $\psi$ at sample $k$. The state-formula semantics are
\[
\begin{aligned}
    (\mathbf x,k)\models\top
        &\quad\Longleftrightarrow\quad \text{true},\\
    (\mathbf x,k)\models\mu
        &\quad\Longleftrightarrow\quad h_\mu(x_k)\ge0.
\end{aligned}
\]
For compound state formulas, they are defined recursively by
\[
\begin{aligned}
    &(\mathbf x,k)\models\psi_1\land\psi_2\\
    &\quad\Longleftrightarrow\quad
        (\mathbf x,k)\models\psi_1\ \text{and}\
        (\mathbf x,k)\models\psi_2,\\
    &(\mathbf x,k)\models\psi_1\lor\psi_2\\
    &\quad\Longleftrightarrow\quad
        (\mathbf x,k)\models\psi_1\ \text{or}\
        (\mathbf x,k)\models\psi_2.
\end{aligned}
\]
Because state formulas depend only on $x_k$, we also write
$x_k\models\psi$ for $(\mathbf x,k)\models\psi$.

The bounded until semantics are
\begin{equation}\label{eq:until-semantics}
\begin{aligned}
    &(\mathbf x,k)\models
        \psi_1\,\untilOp[{[\underline T,\overline T]}]\psi_2\\
    &\quad\Longleftrightarrow\quad
        \exists j\in\mathbb N_0,\ j\ge k:\\
    &\qquad (j-k)\Delta t\in[\underline T,\overline T],\\
    &\qquad (\mathbf x,j)\models\psi_2,\quad\text{and}\\
    &\qquad (\mathbf x,i)\models\psi_1
        \quad\forall i\in\{k,\ldots,j-1\}.
\end{aligned}
\end{equation}
The disjunctive task semantics are
\[
    (\mathbf x,k)\models\Phi
    \quad\Longleftrightarrow\quad
    \exists\ell\in\{1,\ldots,N_\varphi\}:
    (\mathbf x,k)\models\varphi_\ell.
\]
The bounded eventually operator is included as the special case
\[
    \EvOp[{[\underline T,\overline T]}]\psi
    \equiv\top\,\untilOp[{[\underline T,\overline T]}]\psi.
\]
Negation of temporal formulas and nested temporal operators are outside
the specified fragment. All quantifiers in these semantics range over
sample indices, rather than over continuous time.

\subsection{Problem Formulation}
\label{sec:problem}

Given the system~\eqref{eq:state_dynamics} and an MITL specification
\begin{equation}
	\Phi =
	\bigvee_{\ell=1}^{N_\varphi}
	\left(
	\psi_1^\ell\,\untilOp[{[0,T_\ell]}]\,\psi_2^\ell
	\right),
	\label{eq:problem-specification}
\end{equation}
learn an actor network $\pi_w(x_k,\nu_k)$, the associated bounded feedback law
$u_k=\mu_w(x_k,\nu_k)$, and a neural barrier critic
$b_\theta(x_k,\nu_k)$, where $w$ and $\theta$ are neural-network parameters, such that:
\begin{enumerate}
	\item $b_\theta(x,\nu)>0$ for augmented states $(x,\nu)$ from
	which $\Phi$ remains satisfiable under $\mu_w$; and
	\item the closed-loop trajectory generated by
	$u_k=\mu_w(x_k,\nu_k)$ satisfies $\Phi$ whenever
	$b_\theta(x_0,0)\ge 0$.
\end{enumerate}
\section{Barrier Function Construction}
\label{sec:barrier}

This section constructs barrier functions for MITL specifications.
We first define the discrete-time CBF, then build barrier functions for state
and clock predicates, their propositional combinations, and finally
derive the recursive CBF for the bounded Until operator via its recursive
expansion law

\begin{definition}[Discrete-Time Control Barrier Function~\cite{agrawal2017discrete}]
\label{def:discrete_time_cbf}
Let $b:X\times\mathbb{R}_{\ge0}\to\mathbb{R}$ define the
safe set $\mathcal{C}:=\{(x,\nu)\mid b(x,\nu)\ge 0\}$.
The function $b$ is a \emph{discrete-time control barrier function (DTCBF)}
for the augmented system~\eqref{eq:state_dynamics} if there exists a
class-$\mathcal{K}$ function $\alpha$ such that, for all
$(x_k,\nu_k)\in\mathcal{C}$,
\[
    \sup_{u_k\in\mathcal{U}}
    \Bigl[b\bigl(F_{\Delta t}(x_k,u_k),\,\nu_k+\Delta t\bigr)
    - b(x_k,\nu_k)\Bigr]
    \ge -\alpha\bigl(b(x_k,\nu_k)\bigr).
\]
\end{definition}

\subsection{Clock Augmentation of the Until Operator}
\label{subsec:barrier_construction}

Since $\Phi$ is a disjunction of subformulas $\Psi_\ell$, we construct
a CBF for each
$\Psi_\ell = \psi_1^\ell\,\untilOp[{[\underline T,\overline T]}]\,\psi_2^\ell$
in turn, where $\psi_1^\ell,\psi_2^\ell$ are propositional formulas over
$x$. For notational clarity we suppress the branch index $\ell$ in the
remainder of this section and write $\psi_1\,\untilOp[{[\underline
T,\overline T]}]\,\psi_2$.

To eliminate explicit time bounds from the Until operator, we augment each
propositional formula with a \emph{clock predicate} over the clock
variable $\nu$. Let $a\coloneqq \psi_1 $ and $ a'\coloneqq \psi_2$. Each operand of the Until formula then takes the form
\begin{equation}
    \bigl(a \land p\bigr)\;\untilOp[]\;\bigl(a' \land p'\bigr),
    \label{eq:augmented-until}
\end{equation}
Where  $a$ is the state formula that must remain satisfied until completion of the task, and $a'$ is the terminal state formula whose satisfaction completes the task.   Let $p$ and $p'$ denote the clock predicate over $\nu$ that encode the timing constraints associated with $a$ and $a'$. The timed Until $\untilOp[{[\underline T,\overline T]}]$
is thereby replaced by an untimed Until $\untilOp$ over the augmented
state $(x,\nu)$. We write
\begin{equation}
    \varphi_1 \coloneqq a\land p,
    \qquad
    \varphi_2 \coloneqq a'\land p'
    \label{eq:sec3_augmented_operands}
\end{equation}
for the two augmented operands.

	\subsection{Barrier for State Predicates}
\label{subsec:sec3_state_barrier}

Each state predicate $a$ is associated with a \emph{barrier function}
\begin{equation}
    b(x;\,a) \;=\; h_a(x),
    \label{eq:state_barrier}
\end{equation}
where $h_a:X\to\mathbb{R}$ is a signed distance like function
satisfying
\begin{equation}
    h_a(x) \;\geq\; 0 \;\iff\; x \models a.
    \label{eq:barrier-condition}
\end{equation}
That is, $h_a(x)$ is non-negative precisely when $x$ satisfies predicate
$a$, and its magnitude $|h_a(x)|$ quantifies the degree of satisfaction
or violation.

\subsection{Barrier for Clock Predicates}
\label{subsec:sec3_clock_barrier}

For a clock predicate $p$, we define
\begin{equation}
    \label{eq:clock_logistic_barrier}
    b(\nu;p)=
    \begin{cases}
        L_p\left[\sigma(k_p(c-\nu))-\frac12\right],
            & p:\nu\le c,\\
        L_p\left[\sigma(k_p(\nu-c))-\frac12\right],
            & p:\nu\ge c,
    \end{cases}
\end{equation}
where $\sigma(z)=(1+e^{-z})^{-1}$, $c\ge0$ is the
time threshold, and $L_p>0$ and $k_p>0$ control the
scale and steepness, respectively. Since $\sigma$ is
strictly increasing and $\sigma(0)=1/2$, these
functions satisfy
\[
    b(\nu;p)\ge0 \iff \nu\models p.
\]
Here, $\nu\models p$ means that the clock value $\nu$
satisfies $p$.

For a conjunction of clock predicates
$p=\bigwedge_{i=1}^{M}p_i$, we define
\begin{equation}
    b(\nu;p)=\min_{i=1,\ldots,M}b(\nu;p_i).
    \label{eq:sec3_clock_conjunction}
\end{equation} 
For gradient-based training, this exact minimum is replaced by the
smooth operator $\mathsf{smin}_\beta$ defined in
Section~\ref{subsec:critic_loss}, the exact minimum is retained for
the logical sign semantics.
\subsection{Composite Predicate Barriers}
\label{subsec:sec3_composite}

The augmented operands~\eqref{eq:sec3_augmented_operands} conjoin a
state predicate with a clock predicate. Their barriers are therefore
obtained as
\begin{align}
    h_1(x,\nu) &\coloneqq \min\!\bigl(b(x;\,a),\;b(\nu;\,p)\bigr),
    \label{eq:sec3_h1}\\
    h_2(x,\nu) &\coloneqq \min\!\bigl(b(x;\,a'),\;b(\nu;\,p')\bigr),
    \label{eq:sec3_h2}
\end{align}
so that $h_1(x,\nu)\ge 0\iff(x,\nu)\models\varphi_1$ and
$h_2(x,\nu)\ge 0\iff(x,\nu)\models\varphi_2$.

Here, $(x,\nu)\models\varphi_i$ means that the state and clock
predicates of $\varphi_i$ hold at the augmented state $(x,\nu)$.
We also write
\[
    b((x,\nu);\varphi_i)\coloneqq h_i(x,\nu),
    \qquad i\in\{1,2\}.
\]

\subsection{Barrier for the Bounded Until Operator}
\label{subsec:sec3_until}
After clock augmentation, the untimed until operator satisfies the
expansion law
\[
    \varphi_1\,\untilOp[] \,\varphi_2
    \;\equiv\;
    \varphi_2 \;\lor\; \bigl(\varphi_1 \land \bigcirc(\varphi_1\,\untilOp\,\varphi_2)\bigr),
\] 
where $\bigcirc$ denotes the next-time operator, which advances the
augmented system by one sampling step.
The following theorem states that a candidate barrier function for a
bounded-Until formula is a valid discrete-time control barrier function
if it satisfies the terminal boundary condition, the recursive Until
relation before the deadline, and the one-step CBF feasibility
condition.

\begin{theorem}[Discrete time CBF for the Until Operator]
\label{thm:cbf-until}
Given the discrete-time system $x_{k+1}=F_{\Delta t}(x_k,u_k)$ with clock $\nu_{k+1}=\nu_k+\Delta t$ tracking elapsed time. 
Let $N=\overline T/\Delta t\in\mathbb N$ and define the finite clock
grid $\mathcal T_N=\{k\Delta t:k=0,\ldots,N\}$. 
Let
$\alpha:\mathbb R_{\geq0}\to\mathbb R_{\geq0}$
be a class-$\mathcal K$ function satisfying
\[
\alpha(s)\leq s,
\qquad
\forall s\geq0.
\]
Let $b_{\mathbf U}:X\times\mathcal T_N\to\mathbb R$, written as
\[
    b_{\mathbf U}(x_k,\nu_k)
    =
    b\bigl((x_k,\nu_k);
    \varphi_1\untilOp\varphi_2\bigr)
\]
be a candidate barrier function for the Until formula
$\varphi_1\untilOp\varphi_2$, and define
\[
    \mathcal C
    =
    \left\{
        (x,\nu)\in X\times\mathcal T_N:
        b_{\mathbf U}(x,\nu)\geq0
    \right\}.
\]

Suppose that $b_{\mathbf U}$ satisfies the following three conditions.

\medskip
\noindent
\textbf{Condition 1: Terminal boundary condition.}

At the upper deadline $\overline T$, the Until formula can only be
satisfied by its terminal predicate:
\begin{equation}
    b_{\mathbf U}(x,\overline T)
    =
    h_2(x,\overline T)
    \qquad
    \forall x\in X,
    \label{eq:until_boundary_theorem}
\end{equation}
where $\overline T$ is the upper bound of the Until interval
$[\underline T,\overline T]$.

\medskip
\noindent

For every $(x_k,\nu_k)\in\mathcal C$ with
$\nu_k<\overline{T} $ and there exists a control input $u_k \in \mathcal{U}$ with 
\[
(x_{k+1},\nu_{k+1})
=
\bigl(F_{\Delta t}(x_k,u_k),\nu_k+\Delta t\bigr),
\]
 such that the following two conditions hold:

\textbf{Condition 2: Recursive Until relation.}
 
\begin{equation}
    \begin{aligned}
        b_{\mathbf U}(x_k,\nu_k)
        =
        \max\Bigl(
            &h_2(x_k,\nu_k),\\
            &\min\bigl(
                h_1(x_k,\nu_k),\,
                b_{\mathbf U}(x_{k+1},\nu_{k+1})
            \bigr)
        \Bigr)
    \end{aligned}
    \label{eq:until_barrier}
\end{equation}

\textbf{Condition 3: One-step control feasibility.}
\begin{equation}
    b_{\mathbf U}(x_{k+1},\nu_{k+1})
    -
    b_{\mathbf U}(x_k,\nu_k)
    +
    \alpha\!\left(
        b_{\mathbf U}(x_k,\nu_k)
    \right)
    \geq0,
    \label{eq:cbf-until-controller}
\end{equation}
Then $b_{\mathbf U}$ is a valid discrete-time control barrier function for
$\varphi_1\untilOp\varphi_2$. 
Moreover, the set $\mathcal C$ is forward invariant under any
control policy satisfying ~\eqref{eq:cbf-until-controller}.

\end{theorem}

\begin{proof}
Let $\{x_k\}_{k=0}^{N}$ be a trajectory generated by a policy that
satisfies~\eqref{eq:cbf-until-controller} at every state in $\mathcal C$
before the deadline, and suppose $b_{\mathbf U}(x_0,0)\ge0$.
If $b_{\mathbf U}(x_k,\nu_k)\ge0$ for some $k<N$, then
Condition~3 gives
\[
    b_{\mathbf U}(x_{k+1},\nu_{k+1})
    \ge b_{\mathbf U}(x_k,\nu_k)
       -\alpha\!\left(b_{\mathbf U}(x_k,\nu_k)\right)
    \ge0,
\]
where the last inequality uses $0\le\alpha(s)\le s$ for $s\ge0$.
Induction therefore gives $b_{\mathbf U}(x_k,\nu_k)\ge0$ for all
$k=0,\ldots,N$; hence $\mathcal C$ is forward invariant over the
finite horizon.

Define the first terminal-satisfaction index
\[
    \tau\coloneqq\min\bigl\{k\in\{0,\ldots,N\}:\
        h_2(x_k,\nu_k)\ge0\bigr\}.
\]
This set is nonempty because the terminal boundary condition gives
\[
    b_{\mathbf U}(x_N,\overline T)
    =h_2(x_N,\overline T)\ge0.
\]
For every $k<\tau$, we have $h_2(x_k,\nu_k)<0$. Since
Condition~2 and $b_{\mathbf U}(x_k,\nu_k)\ge0$ imply
\[
    b_{\mathbf U}(x_k,\nu_k)
    =\max\!\left\{h_2(x_k,\nu_k),
        \min\!\left(h_1(x_k,\nu_k),
            b_{\mathbf U}(x_{k+1},\nu_{k+1})\right)\right\},
\]
the second argument of the maximum must be nonnegative. In particular,
$h_1(x_k,\nu_k)\ge0$ for every $k<\tau$. By the sign semantics of the
augmented predicate barriers, $h_1(x_k,\nu_k)\ge0$ means that the
continuation predicate holds before $\tau$, while
$h_2(x_\tau,\nu_\tau)\ge0$ means that the terminal predicate holds at
$\tau$ within its allowed time interval. Thus the trajectory satisfies
$\varphi_1\untilOp\varphi_2$.
\end{proof}

\section{Actor-Critic Neural CBF Framework for Single Bounded-Until MITL formula}

This section presents the actor-critic formulation used to learn the
neural control barrier function $b_\theta(x_k,\nu_k)$ and the feedback
controller $\pi_w(x_k,\nu_k)$. 

\subsection{Actor-Critic Formulation}
\label{subsec:actor_critic_formulation}

Consider the MITL Until formula
$\varphi\coloneqq\varphi_1\untilOp[]\varphi_2$.
The critic $b_\theta(x_k,\nu_k)$ approximates the recursive Until
barrier $b_{\mathbf U}(x_k,\nu_k)$ associated with
$\varphi_1\untilOp\varphi_2$ using the smooth recursive target
$\widehat b^n$ defined in~\eqref{eq:bellman-target-smooth}.
The actor $\pi_w(x_k,\nu_k)$ is a neural network with parameters $w$.
We denote its associated bounded feedback law by
\[
    \mu_w(x_k,\nu_k)
    \coloneqq
    u_{\max}\odot\tanh\!\bigl(\pi_w(x_k,\nu_k)\bigr),
    \qquad
    u_k=\mu_w(x_k,\nu_k).
\]
Training alternates between critic and actor updates. At each episode,
transitions are collected using the current actor, with exploration,
and stored in a replay buffer. A minibatch from this buffer is first
used to update the critic. After the critic update, its parameters are
held fixed during the actor update, while the actor is trained using
one-step rollouts to satisfy the discrete-time CBF condition induced by
the current critic, as described in Section~\ref{subsec:actor_loss}.

\subsection{Critic Loss}
\label{subsec:critic_loss}

We use the recursive Until construction from
Section~\ref{subsec:sec3_until} to define the training target for the
neural barrier critic. 
To enable gradient-based learning, the nonsmooth minimum and maximum
operators are replaced by the log-sum-exp approximations
\begin{align}
    \mathsf{smin}_{\beta}(r_1,r_2)
    &\coloneqq
    -\frac{1}{\beta}
    \log\!\left(
        e^{-\beta r_1}+e^{-\beta r_2}
    \right),
    \label{eq:smooth_min}\\
    \mathsf{smax}_{\beta}(r_1,r_2)
    &\coloneqq
    \frac{1}{\beta}
    \log\!\left(
        e^{\beta r_1}+e^{\beta r_2}
    \right),
    \label{eq:smooth_max}
\end{align}
where $\beta>0$ controls the smoothing level. These operators satisfy $    \mathsf{smin}_{\beta}(r_1,r_2)
    \le \min\{r_1,r_2\},
    \quad
    \mathsf{smax}_{\beta}(r_1,r_2)
    \ge \max\{r_1,r_2\},$
and converge pointwise to the exact minimum and maximum as
$\beta\to\infty$. Consequently, for finite $\beta$, the resulting
smooth barriers approximate the exact Boolean barriers and may have
shifted zero level sets.

Using these smooth operators, we define the smooth continuation and
terminal predicate barriers as
\begin{align}
    \widetilde h_1(x_k,\nu_k)
    &\coloneqq
    \mathsf{smin}_{\beta}\!\left(
        b(x_k;\,a),
        b(\nu_k;\,p)
    \right),
    \label{eq:smooth_continuation_barrier}\\
    \widetilde h_2(x_k,\nu_k)
    &\coloneqq
    \mathsf{smin}_{\beta}\!\left(
        b(x_k;\,a'),
        b(\nu_k;\,p')
    \right).
    \label{eq:smooth_terminal_barrier}
\end{align}
Here $b(x_k;\,a)$ and $b(x_k;\,a')$ are the state-predicate barriers
defined in~\eqref{eq:state_barrier}, while $b(\nu_k;\,p)$ and
$b(\nu_k;\,p')$ are the clock-predicate barriers defined in
\eqref{eq:clock_logistic_barrier} and~\eqref{eq:sec3_clock_conjunction}.
Throughout, $h_1$ and $h_2$ denote the exact composite predicate barriers
from Section~\ref{subsec:sec3_composite}, whereas $\widetilde h_1$ and
$\widetilde h_2$ denote their smooth training approximations.

At each training step, a minibatch $\mathcal B$ of
$N_{\mathcal B}\coloneqq|\mathcal B|$ transitions
$(x_k^n,\nu_k^n,u_k^n,x_{k+1}^n,\nu_{k+1}^n)_{n=1}^{N_{\mathcal B}}$
is sampled from the replay buffer, where superscript $n$ indexes
samples. The smooth sub-barriers $\widetilde h_1$ and $\widetilde h_2$
are evaluated at each sample.
\begin{align}
    \widehat{b}^n \coloneqq{}&
        \mathsf{smax}_\beta\!\Bigl(
            \widetilde h_2(x_k^n,\nu_k^n),
            \nonumber\\
    &\qquad
        \mathsf{smin}_\beta\!\bigl(
            \widetilde h_1(x_k^n,\nu_k^n),\;
            \bar{b}_\theta(x_{k+1}^n,\nu_{k+1}^n)
        \bigr)\Bigr),
    \label{eq:bellman-target-smooth}
\end{align}
where $\bar b_\theta$ denotes the critic with stopped gradients. When
the terminal predicate is already satisfied, the target is frozen to the
terminal predicate barrier:
\begin{equation}
    \widehat{b}^n
    \leftarrow
    \begin{cases}
        \widetilde h_2(x_k^n,\nu_k^n), & \text{if } \widetilde h_2(x_k^n,\nu_k^n)>0,\\
        \widehat{b}^n,           & \text{otherwise.}
    \end{cases}
    \label{eq:bellman-target-correction}
\end{equation}
This $\varphi_2$-freeze, i.e., $\widetilde h_2(x_k^n,\nu_k^n)>0$ prevents unnecessary Bellman bootstrapping
through terminal states where $\varphi_2$ is already satisfied.

The Bellman residual minimizes squared deviation from the target:
\begin{equation}
    \label{eq:critic-td}
    \mathcal{L}_{\mathrm{Bellman}}(\theta)
    \coloneqq
    \frac{1}{N_{\mathcal B}}\sum_{n=1}^{N_{\mathcal B}}
    \Bigl(b_\theta(x_k^n,\nu_k^n) - \widehat{b}^n\Bigr)^2.
\end{equation}

To encourage positivity at sampled initial states, let $\mathcal{B}_0$ contain the indices of initial replay samples satisfying the hard continuation predicate.To enforce positivity of the learned barrier at admissible initial
states, we introduce
\begin{equation}
    \mathcal{L}_{\mathrm{init}}(\theta)
    \coloneqq
    \frac{\lambda_{\mathrm{init}}}{|\mathcal{B}_{0}|}
    \sum_{n\in\mathcal{B}_{0}}
    \max\left(
        0,\,
        \varepsilon_0-b_\theta(x_k^n,0)
    \right).
    \label{eq:initial-state-loss}
\end{equation}
This loss enforces the positive margin
$b_\theta(x_k^n,0)\geq\varepsilon_0$ on admissible initial
samples. If $\mathcal{B}_{0}=\varnothing$, we set
$\mathcal{L}_{\mathrm{init}}(\theta)=0$.

The boundary loss enforces the Until boundary condition at the
 deadline. Let
\[
    \mathcal{I}_{\overline T}
    \coloneqq
    \{n:\nu_k^n=\overline T\}
\]
denote the set of minibatch samples whose clock value reaches the
deadline. For each $n\in\mathcal{I}_{\overline T}$, define the boundary
target
\[
    b_{\mathrm{bd}}^n
    \coloneqq
    \widetilde h_2(x_k^n,\overline T),
\]
which corresponds to the terminal state predicate at the deadline. The
terminal-boundary loss is
\begin{equation}
    \mathcal{L}_{\mathrm{boundary}}(\theta)
    \coloneqq
    \frac{\lambda_{\mathrm{boundary}}}{|\mathcal{I}_{\overline T}|}
    \sum_{n\in\mathcal{I}_{\overline T}}
    \left|
        b_\theta(x_k^n,\nu_k^n)-b_{\mathrm{bd}}^n
    \right|.
    \label{eq:boundary-loss}
\end{equation}
If $\mathcal{I}_{\overline T}=\varnothing$, then
$\mathcal{L}_{\mathrm{boundary}}(\theta)$ is set to zero.

 Let $\mathrm{terminal}^n\in\{-1,0,1\}$ denote the rollout termination
flag for sample $n$, where $\mathrm{terminal}^n=1$ indicates satisfaction
of $\varphi_2$, $\mathrm{terminal}^n=-1$ indicates violation of
$\varphi_1$ before satisfaction of $\varphi_2$, and
$\mathrm{terminal}^n=0$ indicates a non-terminal transition. Define $    \mathcal{B}_+
    \coloneqq
    \{n:\mathrm{terminal}^n=1\},
    \qquad
    \mathcal{B}_-
    \coloneqq
    \{n:\mathrm{terminal}^n=-1\},$
and $    \mathcal I_{\mathrm{act}}
\coloneqq
\{n\in\{1,\ldots,N_{\mathcal B}\}:\mathrm{terminal}^n=0\}.$
The sign-anchoring loss is
\begin{align}
    \mathcal{L}_{\mathrm{label}}(\theta)
    \coloneqq{}&
    \frac{\lambda_{\mathrm{safe}}}{|\mathcal{B}_+|}
    \sum_{n\in\mathcal{B}_+}
    \bigl(\max(0,-b_\theta^n)\bigr)
    \nonumber\\
    &+
    \frac{\lambda_{\mathrm{unsafe}}}{|\mathcal{B}_-|}
    \sum_{n\in\mathcal{B}_-}
    \bigl(\max(0,\,b_\theta^n)\bigr).
    \label{eq:label-loss}
\end{align}
 Here $b_\theta^n \coloneqq b_\theta(x_k^n,\nu_k^n)$.This term pushes $b_\theta(x_k^n,\nu_k^n)\ge0$ on success states and
$b_\theta(x_k^n,\nu_k^n)\le0$ on failure states, anchoring the sign so the Bellman
recursion propagates the correct satisfiability information.Each contribution is set to zero when its index set is empty.

The full critic loss is
\begin{align}
    \mathcal{L}_{\mathrm{critic}}(\theta)
    ={}&
    \mathcal{L}_{\mathrm{Bellman}}(\theta)
    +
    \mathcal{L}_{\mathrm{boundary}}(\theta)
    +
    \mathcal{L}_{\mathrm{init}}(\theta)
    \nonumber\\
    &+
    \mathcal{L}_{\mathrm{label}}(\theta)
        \label{eq:critic-loss}
\end{align}

The finite-horizon convergence result below considers a fixed,
single-valued, and continuous bounded feedback law
$\mu_w:X\times\mathcal T_N\to\mathcal U$. The corresponding recursive
barrier $b^*$ is therefore defined with respect to this fixed policy.

\begin{theorem}[Conditional finite-horizon critic convergence]
\label{thm:convergence-main}
Under Assumptions~\ref{ass:bounded}, \ref{ass:function-class},
\ref{ass:support}, and~\ref{ass:prop-cbf}, stated in
Appendix~\ref{app:convergence}, consider a fixed-policy critic-training
sequence $\{\theta_j\}$ that converges to $\theta_\infty$. Suppose the
limiting critic satisfies the exact terminal condition and Bellman
recursion on the support of the sampled state--clock distribution.
If the corresponding residuals are continuous, then
$b_{\theta_\infty}=b^*$ on
$\operatorname{supp}(\rho_{\mathcal D})$.
\end{theorem}

\begin{proof}
See Appendix~\ref{app:convergence}.
\end{proof}

\label{sec:actor_critic}

\subsection{Actor Loss}
\label{subsec:actor_loss}
 
The actor $\pi_w$ is trained to satisfy the discrete-time CBF condition
of Theorem~\ref{thm:cbf-until} with 
$\alpha(s)=\gamma_d s$ (a different $\alpha$ can be selected, with small modification of the loss function), with critic
parameters $\theta$ frozen. Substituting $\alpha(s)=\gamma_d s$ into
the CBF condition $b_{\mathbf{U}}(x_{k+1},\nu_{k+1})-b_{\mathbf{U}}(x_k,\nu_k)
\ge -\alpha(b_{\mathbf{U}}(x_k,\nu_k))$ gives
$b_{\mathbf{U}}(x_{k+1},\nu_{k+1})\ge(1-\gamma_d)\,b_{\mathbf{U}}(x_k,\nu_k)$, which we enforce via the residual
\begin{equation}
    \label{eq:discrete-cbf-residual}
    r_d^n\coloneqq
    b_\theta(x_{k+1}^n,\nu_{k+1}^n)
    -(1-\gamma_d)\,b_\theta(x_k^n,\nu_k^n),
\end{equation}
where $b_\theta(x_k,\nu_k)$ is treated as a fixed baseline.
The condition $r_d^n\ge 0$ is the discrete CBF condition;
we additionally enforce a margin $\delta_d>0$ to push the system
strictly away from the boundary $\partial\mathcal{C}$.

The actor loss penalizes violations of the discrete-time CBF
condition with margin $\delta_d$ over the non terminal mini-batch
indices $\mathcal I_{\mathrm{act}}$:
\begin{equation}
    \label{eq:decrease-loss}
    \mathcal L_{\mathrm{dec}}(w)
    \coloneqq
    \frac{1}{|\mathcal I_{\mathrm{act}}|}
    \sum_{n\in\mathcal I_{\mathrm{act}}}
    \max\!\left(0,\delta_d-r_d^n\right).
\end{equation}
where $\delta_d>0$ are margins. If $\mathcal I_{\mathrm{act}}=\varnothing$, we set
$\mathcal L_{\mathrm{dec}}(w)=0$.

The critic parameters remain fixed during the actor update.
 Gradients flow through
$b_\theta(x_{k+1},\nu_{k+1})$ into $\pi_w$ via $F_{\Delta t}$.
The full actor loss is
\begin{equation}
    \label{eq:actor-loss-discrete}
    \mathcal{L}_{\mathrm{actor}}(w)
    = \mathcal{L}_{\mathrm{dec}}(w)
\end{equation}

Here $    \mathcal I_{\mathrm{act}}
\coloneqq
\{n\in\{1,\ldots,N_{\mathcal B}\}:\mathrm{terminal}^n=0\}.$

\section{Handling Disjunctive Specifications}
\label{sec:disjunctive}

We extend the single-Until AC-CBF construction to disjunctive tasks of
the form
\begin{equation}
    \Phi =
    \bigl(\varphi_1^{(1)}\untilOp\varphi_2^{(1)}\bigr)
    \;\lor\;
    \bigl(\varphi_1^{(2)}\untilOp\varphi_2^{(2)}\bigr).
    \label{eq:disjunctive-specification}
\end{equation}

For each branch $i\in\{1,2\}$, we associate an independent
actor-critic pair $(b_{\theta_i},\pi_{w_i})$, where
$b_{\theta_i}$ is the branch critic and $\pi_{w_i}$ is the
corresponding feedback policy. Let $h_{1,i}$ and $h_{2,i}$ denote
the continuation and terminal predicate barriers for branch $i$,
respectively.

For each branch $i\in\{1,2\}$, the critic target for a sampled
transition $(x_k,\nu_k,u_k,x_{k+1},\nu_{k+1})$ is
\begin{align}
    \widehat b_i(x_k,\nu_k)
    ={}& \mathsf{smax}_\beta\Bigl(
        h_{2,i}(x_k,\nu_k),
        \nonumber\\
    &\qquad
        \mathsf{smin}_\beta\bigl(
            h_{1,i}(x_k,\nu_k),
            b_{\theta_i}(x_{k+1},\nu_{k+1})
        \bigr)
    \Bigr).
    \label{eq:disjunctive-critic-target}
\end{align}

The critic $b_{\theta_i}$ is trained to regress to
$\widehat b_i$ using the same critic loss as in the single-Until case.
Thus, the recursive barrier-learning rule is unchanged; it is applied
independently to each disjunctive branch.

\paragraph{OR manager.}
At execution time, each branch tracks a mode
$m_i\in\{\textsc{active},\textsc{accept},\textsc{reject}\}$. A branch
enters \textsc{accept} when its terminal predicate $\varphi_2^{(i)}$
is satisfied, and it enters \textsc{reject} when its continuation
predicate $\varphi_1^{(i)}$ is violated before acceptance. The
disjunction is satisfied as soon as either branch enters
\textsc{accept}, it fails if both branches enter \textsc{reject}. If at
least one branch remains active, control is chosen from the active
branch with the largest critic value.

For monitoring and visualization, we define the aggregate OR critic
\begin{equation}
    \label{eq:or-critic}
    b_{\Phi}(x,\nu)
    =
    \mathsf{smax}_\beta
    \bigl(
        b_{\theta_1}(x,\nu),\,
        b_{\theta_2}(x,\nu)
    \bigr),
\end{equation}
 which provides a smooth approximation of the critic value of the
most favorable active branch. The active branch with the highest critic value
is selected greedily:
\begin{equation}
    \label{eq:or-selection}
    i^\star
    =
    \arg\max_{i\in\mathcal{A}(x,\nu)}
    b_{\theta_i}(x,\nu),
    \qquad
    u
    =
    u_{\max}\tanh\!\bigl(\pi_{w_{i^\star}}(x,\nu)\bigr),
\end{equation}
where $\mathcal{A}(x,\nu)$ denotes the set of branches that are
currently active.

\paragraph{Training procedure.}
Each branch is trained independently using the single-Until
actor-critic update. Transitions are collected by rolling out the
corresponding branch policy  and are
stored in a stratified replay buffer. Each branch maintains an independent replay buffer containing up to $100,000$ transitions, with the oldest transitions discarded when capacity is exceeded. Minibatches contain $512$ transitions and use stratified sampling, targeting approximately $20\%$ success transitions, $20\%$ failure transitions, and $10\%$ nonterminal initial transitions, subject to availability. Remaining slots are filled from other nonterminal transitions, with uniform sampling from the full buffer. A critic-only warmup phase
precedes joint training to avoid a
near-zero critic values that provides no useful gradient signal to the actor.

\section{Simulations}
\label{sec:simulations}

We evaluate the proposed   AC-CBF framework on a
non-holonomic Dubins car.   The robot state is
$x=[p_x,p_y,\theta,v]^\top$, and the control input is
$u=[\omega,a]^\top$, where $\omega$ is the angular velocity and
$a$ is the linear acceleration. The continuous-time dynamics are
\begin{equation}
\begin{aligned}
    \dot p_x &= v\cos\theta, & \dot p_y &= v\sin\theta,\\
    \dot\theta &= \omega, & \dot v &= a.
\end{aligned}
\end{equation}
Th discretized  dynamics have a sampling
period of $\Delta t=0.05\,\mathrm{s}$. The control input and velocity bounds
are
\begin{equation}
\begin{aligned}
    |\omega| &\leq 2.0\,\mathrm{rad/s},\qquad
    |a| \leq 2.0\,\mathrm{m/s^2},\\
    0 &\leq v\leq 3.0\,\mathrm{m/s}.
\end{aligned}
\end{equation}
The robot operates in the workspace constraints
$\mathcal{X}_{\mathrm{ws}}=[0,10]\times[0,10]$. The environment contains three static obstacles with centers
\begin{equation}
    \mathcal{O}_{\mathrm{s}}
    =
    \left\{
    [2.5,5.0]^\top,\,
    [7.5,5.0]^\top,\,
    [5.0,6.5]^\top
    \right\},
\end{equation}
with  radius $d_{\mathrm{safe}}=1.0\,\mathrm{m}$.
There are  four moving circular obstacles. Their initial
positions $q_j(0)$, velocities $w_j(0)$, and radii $r_j$ are
\begin{align}
    (q_1(0),w_1(0),r_1)
    &=([8.8,7.0]^\top,[0.8,0.25]^\top,0.35),\\
    (q_2(0),w_2(0),r_2)
    &=([3.0,1.0]^\top,[0.35,-0.6]^\top,0.40),\\
    (q_3(0),w_3(0),r_3)
    &=([5.0,9.0]^\top,[-0.45,-0.30]^\top,0.40),\\
    (q_4(0),w_4(0),r_4)
    &=([7.0,9.0]^\top,[-0.75,-0.30]^\top,0.50).
\end{align}
The moving obstacles follow constant-velocity motion between wall
reflections. 
We define the safety MITL formula as
\begin{align}
    \psi_{\mathrm{safe}}(p,\nu)
    :={}&
    \left(
    \bigwedge_{\bar p\in\mathcal{O}_{\mathrm{s}}}
    \bigl(\|p-\bar p\|_2\geq d_{\mathrm{safe}}\bigr)
    \right)
    \nonumber\\
    &\wedge
    \left(
    \bigwedge_{j=1}^{4}
    \bigl(\|p-q_j(\nu)\|_2\geq r_j\bigr)
    \right)
    \nonumber\\
    &\wedge\bigl(p\in\mathcal{X}_{\mathrm{ws}}\bigr).
\end{align}
$p$ represents the static obstacle coordinates from $\mathcal{O}_{\mathrm{s}}$ .
The disjunctive reach--avoid task is
\begin{equation}
    \Phi=
    \left(\varphi_1^{(1)}\,\untilOp\,\varphi_2^{(1)}\right)
    \lor
    \left(\varphi_1^{(2)}\,\untilOp\,\varphi_2^{(2)}\right),
\end{equation}
where, for each branch $i\in\{1,2\}$,
\begin{align}
    \varphi_1^{(i)}
    &:=\psi_{\mathrm{safe}}(p,\nu)\wedge(\nu<T),\\
    \varphi_2^{(i)}
    &:=\bigl(\|p-g_i\|_2\leq r_{\mathrm{goal}}\bigr)
    \wedge(\nu\leq T).
\end{align}
The goal centers are $g_1=[2.5,8.0]^\top$ and
$g_2=[7.5,8.0]^\top$, with a common goal radius
$r_{\mathrm{goal}}=0.5\,\mathrm{m}$ and deadline
$T=15\,\mathrm{s}$.

Each branch is assigned an independent actor--critic pair. Both
networks are multilayer perceptrons with three hidden layers of
256 units and $\tanh$ activations. We assume full state feedback. The network input contains the
robot state and clock together with the current position and
reflected velocity of each moving obstacle. The resulting
22-dimensional feature vector is
\begin{equation}
\begin{aligned}
    z=\bigl[&p_x,p_y,\cos\theta,\sin\theta,v,\nu,\\
            &q_1^\top,w_1^\top,\ldots,q_4^\top,w_4^\top\bigr]^\top.
\end{aligned}
\end{equation}

Both branches are trained for $45{,}000$ synchronized episodes using
a replay batch size of 512 and a critic-only warm-up of
200 episodes. At each episode, the two branch policies are rolled
out independently from the same robot initial state and
moving-obstacle phase. Each actor and critic is updated using its
own branch data. At deployment, the OR manager compares the active
branch critics and applies the actor associated with the larger
critic value.

\noindent

\begin{figure}[t]
    \centering
    \includegraphics[
        width=\linewidth,
        keepaspectratio
    ]{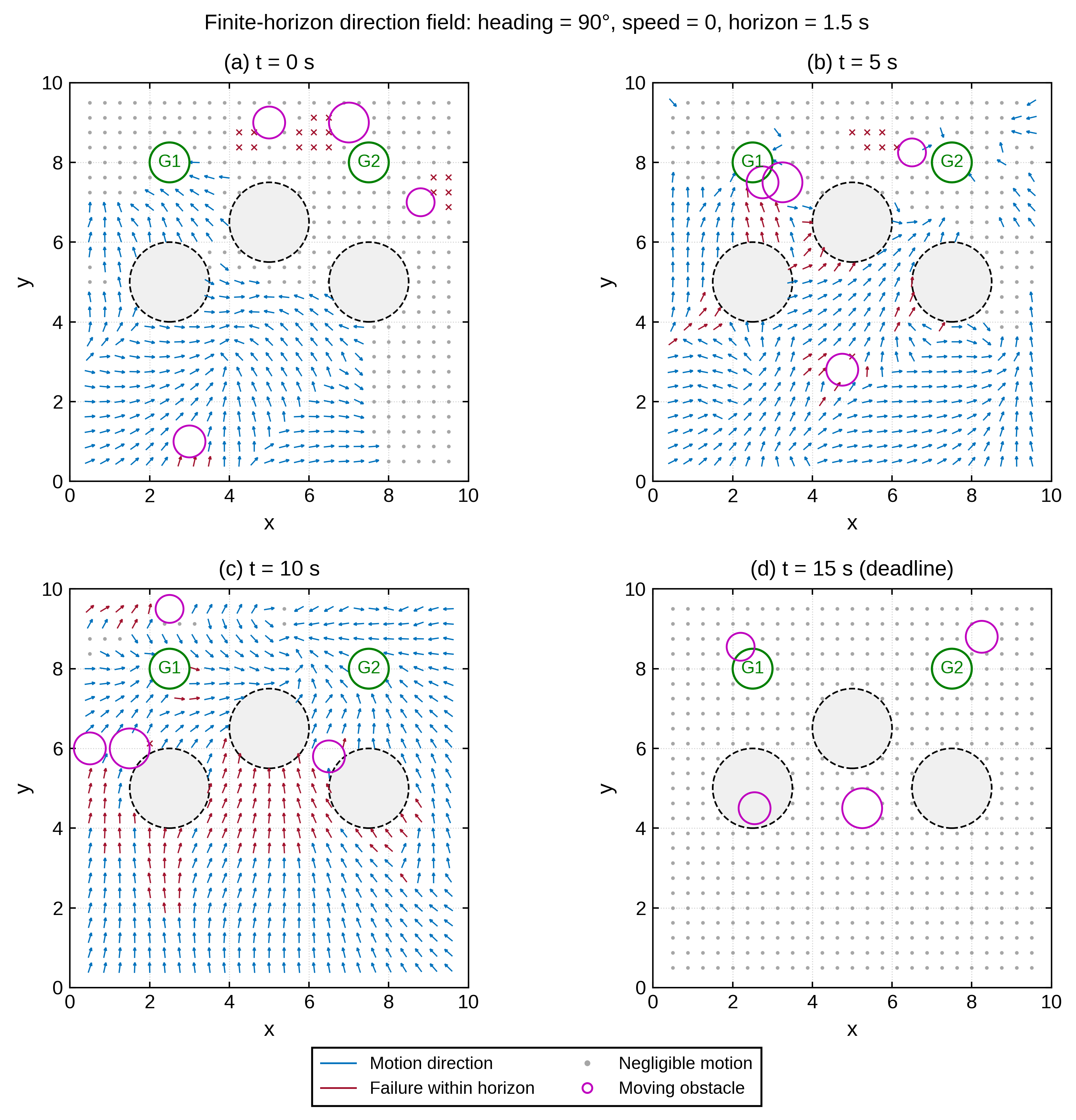}
    \caption{Finite-horizon direction field of the learned AC-CBF
    controller at (a) $\nu=0\,\mathrm{s}$, (b) $\nu=5\,\mathrm{s}$,
    (c) $\nu=10\,\mathrm{s}$, and (d) the deadline
    $\nu=15\,\mathrm{s}$. Each sampled position uses initial heading
    $\theta=\pi/2$, initial speed $v=0\,\mathrm{m/s}$, and a
    $1.5\,\mathrm{s}$ rollout horizon. }
    \label{fig:dubins_direction_field}
\end{figure}

Figure ~\ref{fig:dubins_direction_field} shows the vector filed plot of the learned AC-CBF controller at different clock values $\nu\in\{0,5,10,,15\}{\mathrm{s}}$. At the sampled position, plot shows heading $\theta=\pi/2$ and speed $v=0 \mathrm{m/s}$, using a  horizon of $1.5 \mathrm{s}$. The moving obstacles are also represented according to their corresponding clock positions. Each grid point is initialized independently. Blue arrows show motion direction, red arrows indicate failure within the displayed horizon, while grey dots indicate no or negligible motion. Since the initial speed is zero, the arrows describe motion over the rollout horizon rather than the instantaneous translational velocity at the initial state.At deadline $\nu=15\,\mathrm{s}$ there are no motion arrows.

\noindent
We compare AC-CBF with TD3 on the same Dubins car dynamics, control inputs, workspace constraints, static and  moving obstacles, timing constraints, and disjunctive
reach--avoid task. TD3 observes the same physical quantities,
including the positions and reflected velocities of the moving
obstacles, through a fixed normalized 22-dimensional observation.
TD3 is trained for $10^6$ environment steps using the terminal
reward
\begin{equation}
    R_{\mathrm{term}}=
    \begin{cases}
    +100, & \text{safe entry into either goal},\\
    -100, & \text{static or moving-obstacle collision},\\
    -100, & \text{workspace exit},\\
    -20,  & \text{deadline reached without success},\\
    0,    & \text{otherwise}.
    \end{cases}
    \label{eq:td3-terminal-reward}
\end{equation}
 An
independent validation set of 100 initial states is used to select
the TD3 checkpoint at 990,000 environment steps. The 1,000
initial states used for evaluation are not used in this checkpoint
selection.

\paragraph{Evaluation protocol.}
Both controllers are evaluated on the same 1,000 initial states,
sampled from
\begin{equation}
\begin{aligned}
    p_x(0)&\sim\mathcal{U}[0,10],\qquad
    p_y(0)\sim\mathcal{U}[0,2.2],\\
    \theta(0)&\sim\mathcal{U}[-\pi,\pi),\qquad v(0)=0.
\end{aligned}
\end{equation}
The sampling distribution is conditioned on the saved admissibility
predicate, which excludes states already inside a goal or an
obstacle, or outside the workspace. Each trial resets the moving
obstacles to the same initial positions and velocities. A trial is
successful if the robot reaches either goal within $15\,\mathrm{s}$
without colliding with a static or moving obstacle or leaving the
workspace. Collisions,
workspace constraint failure and timing constraint failures are recorded separately.
Collision checks are performed at the discrete simulation states
with spacing $0.05\,\mathrm{s}$.

AC-CBF satisfies the task in 968 trials (96.8\%),
compared with 328 trials (32.8\%) for the validation-selected TD3
policy.  The total obstacle-collision rates
are  at 2.6\% for AC-CBF and 3.2\% for TD3. The main
failure mode for TD3 is expiration of the deadline, which accounts
for 60.8\% of the trials. AC-CBF has no timing constraint failures on the
evaluation set. Workspace exits occur in 0.6\% of the AC-CBF
trials and 3.2\% of the TD3 trials.

We consider the same 322 initial states where both controller succeeded. On
those subset, the mean arrival time and path length are
$9.35\,\mathrm{s}$ and $9.65\,\mathrm{m}$ for AC-CBF, and
$4.17\,\mathrm{s}$ and $7.56\,\mathrm{m}$ for TD3. Thus, TD3
reaches the goal faster and follows a shorter path when both
controllers succeed. 
The $3.2\%$ of unsuccessful AC-CBF trials may reflect critic approximation error. All 968 successful AC-CBF trials terminate at the right goal,
whereas all 328 successful TD3 trials terminate at the left goal. This is because of the conditions induced by moving obstacles.

\begin{figure}[t]
    \centering
    \includegraphics[width=\columnwidth]
    {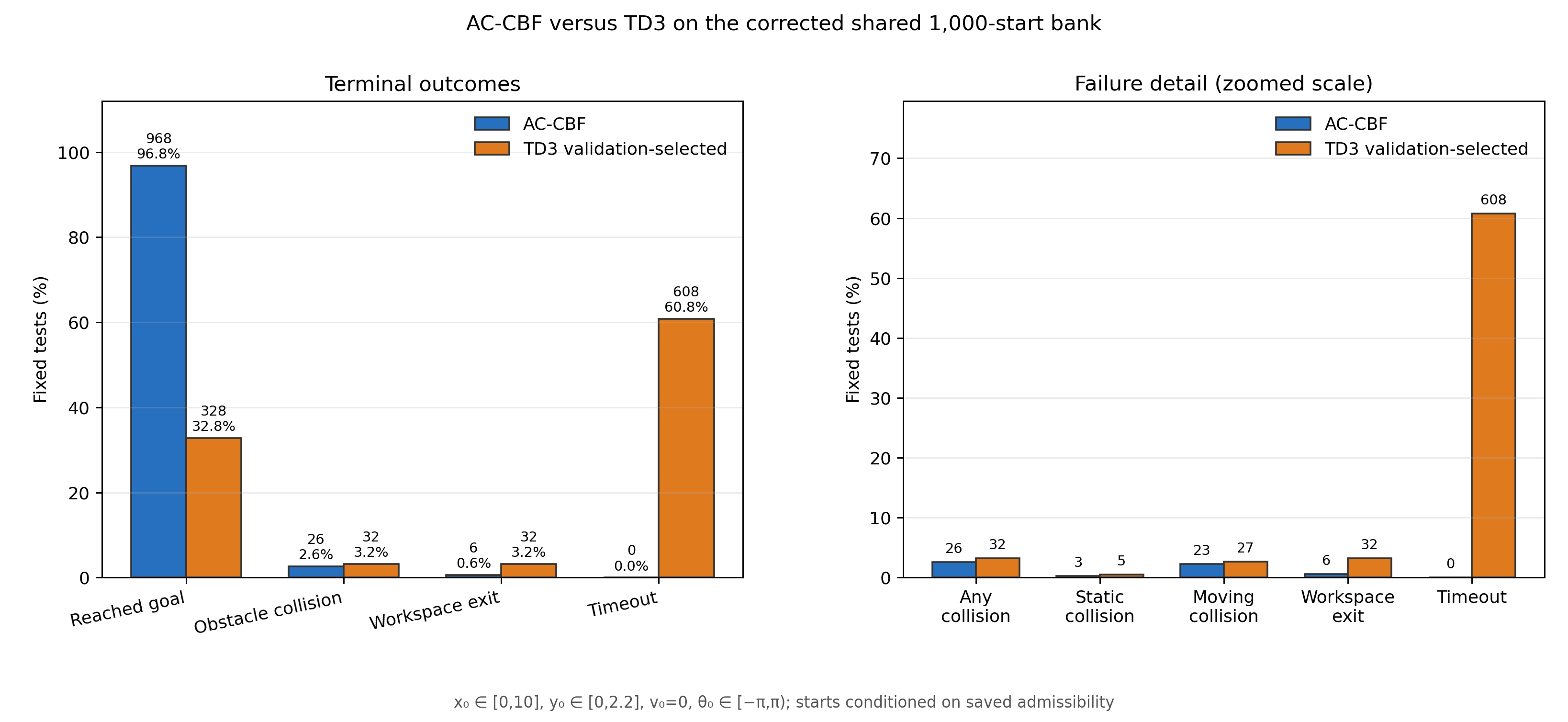}
    \caption{AC-CBF and validation-selected TD3 outcomes on the
    same 1,000 initial states. The left panel shows the
    terminal-outcome distribution. The right panel separates
    static collisions, moving-obstacle collisions, workspace
    exits, and deadline failures.}
    \label{fig:td3_quant}
\end{figure}

\begin{figure}[t]
    \centering
    \includegraphics[width=\columnwidth]
    {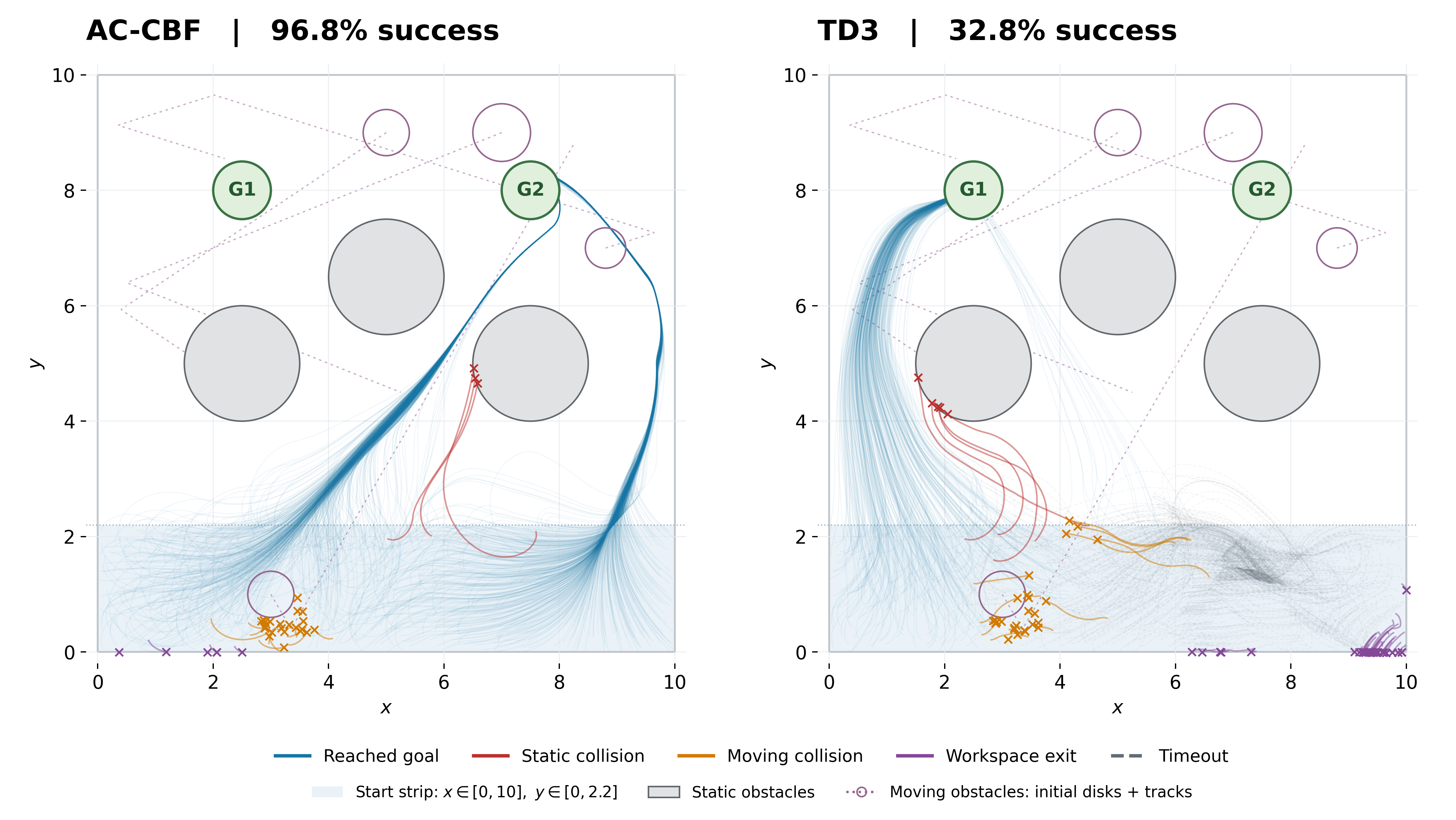}
    \caption{AC-CBF (left) and validation-selected TD3 (right)
    trajectories from the same 1,000 initial states. Grey
    circles denote the static-obstacle exclusion regions, green
    and cyan circles denote the goal regions, and dotted magenta
    curves show the reflected moving-obstacle trajectories.
    Trajectory color indicates the terminal outcome.}
    \label{fig:td3_traj}
\end{figure}

\section{Conclusion}
\label{sec:conclusion}

We proposed an actor-critic neural CBF framework for MITL specifications
where the critic \emph{is} the barrier certificate, trained via a
Bellman target derived from the recursive semantics of the bounded Until
operator. The actor satisfies a discrete-time CBF decrease condition
through the learned critic without a QP solver at runtime, and a modular
OR/disjunction manager handles disjunctive tasks. Simulation results on Dubins car navigation in presence of moving obstacles validate timed goal-reaching with obstacle
avoidance, and barrier visualizations confirm the time-dependent
reachable structure captured by the critic. Current limitations include
kinematic model abstractions. Future work wirll focus on  higher-order dynamics,
nested MITL operators, and hardware deployment.

\appendices

\section{Finite-Horizon Convergence and Satisfaction Proofs}
\label{app:convergence}
\label{sec:convergence}

\subsection{Finite-Horizon Backward Recursion}
 
We first establish existence and uniqueness of the finite-horizon
backward-recursive barrier.
 
\begin{assumption}
\label{ass:bounded}
The exact composite predicate barriers satisfy
$h_i(x,\nu)\in[-M,M]$ for all $(x,\nu)\in X\times\mathcal T_N$,
$i=1,2$, for some $M>0$.
\end{assumption}
 
\begin{lemma}
\label{lem:finite-horizon-recursion}
Consider the finite-horizon case with $\nu_k=k\Delta t$,
$k=0,\ldots,N$, and $\overline T=N\Delta t$. Define $b^*$ by backward
recursion from the base case
\begin{equation}
    \label{eq:base-case-bc}
    b^*(x,\nu_N) \coloneqq h_2(x,\nu_N), \quad \forall\,x\in X,
\end{equation}
as follows. Under Assumption~\ref{ass:bounded}, fix
a bounded feedback policy $u_k=\mu_w(x,\nu_k)$ and define the single-step
policy-evaluation operator
\[
    \mathcal{T}_{\nu_k}^{\mu_w}[b](x)
    \coloneqq
    \max\!\Bigl(
        h_2(x,\nu_k),\;
        \min\!\Bigl(
            h_1(x,\nu_k),\;
            b(x',\nu_{k+1})
        \Bigr)
    \Bigr),
\]
where $x'=F_{\Delta t}(x,\mu_w(x,\nu_k))$. The backward
recursion
\begin{equation}
    \label{eq:backward-recursion}
    b^*(x,\nu_k) = \mathcal{T}_{\nu_k}^{\mu_w}[b^*(\cdot,\nu_{k+1})](x),
    \quad k = N-1,N-2,\ldots,0,
\end{equation}
starting from~\eqref{eq:base-case-bc} is well-posed and produces a
unique solution $b^*(\cdot,\nu)\in C_b(X)$ at each $\nu$
depending on the fixed policy $\mu_w$, though we
suppress this dependence in the notation $b^*$.
\end{lemma}


\begin{proof}
We proceed by backward induction on $k$.

At the terminal clock value $\nu_N$, the boundary condition gives
\[
    b^*(x,\nu_N)=h_2(x,\nu_N).
\]
Thus, $b^*(\cdot,\nu_N)$ is uniquely determined. Moreover,
$h_2(\cdot,\nu_N)\in C_b(X)$ by Assumption~\ref{ass:bounded}.

Suppose that, for some $k<N$, the function
$b^*(\cdot,\nu_{k+1})\in C_b(X)$ is uniquely determined. Since the
policy $\mu_w$ is fixed and single-valued, the successor-state map
\[
    G_k^{\mu_w}(x)
    \coloneqq
    F_{\Delta t}\bigl(x,\mu_w(x,\nu_k)\bigr)
\]
is uniquely determined. Under the continuity assumptions on
$F_{\Delta t}$ and $\mu_w$, the map $G_k^{\mu_w}$ is continuous.
Consequently,
\[
    x\longmapsto
    b^*\bigl(G_k^{\mu_w}(x),\nu_{k+1}\bigr)
\]
belongs to $C_b(X)$.

Because the pointwise minimum and maximum of bounded continuous
functions are also bounded and continuous,
\begin{align}
    b^*(x,\nu_k)
    ={}&
    \max\Bigl(
        h_2(x,\nu_k),\,
        \min\bigl(
            h_1(x,\nu_k),\,
            b^*(G_k^{\mu_w}(x),\nu_{k+1})
        \bigr)
    \Bigr)
\end{align}
defines a unique function in $C_b(X)$. In particular,
\begin{align}
    \left\|b^*(\cdot,\nu_k)\right\|_\infty
    \leq
    \max\Bigl\{
        \left\|h_1(\cdot,\nu_k)\right\|_\infty,\,
        \left\|h_2(\cdot,\nu_k)\right\|_\infty,\,
        \left\|b^*(\cdot,\nu_{k+1})\right\|_\infty
    \Bigr\},
\end{align}
which establishes boundedness.

Therefore, the existence and uniqueness of
$b^*(\cdot,\nu_{k+1})$ imply the existence and uniqueness of
$b^*(\cdot,\nu_k)$. Repeating this argument for
$k=N-1,N-2,\ldots,0$ proves that the finite-horizon backward recursion
produces a unique function $b^*(\cdot,\nu_k)\in C_b(X)$ at every clock
value.
\end{proof}

 
\begin{theorem}[Exact finite-horizon recursion recovers the recursive barrier]
\label{thm:exact-recursion-finite}
Assume that the finite-horizon recursive target is evaluated at
$\nu_k=k\Delta t$, $k=0,\ldots,N$, with terminal condition
\[
b^*(x,\nu_N)=h_2(x,\nu_N).
\]
Assume the function class contains $b^*$. Consider a control policy
$u=\mu_w(x,\nu_k)$ and
$x^+\coloneqq F_{\Delta t}(x,\mu_w(x,\nu_k))$ for the resulting successor
state. Suppose that
\[
b_\theta(x,\nu_N)=h_2(x,\nu_N)
\]
and, for every $k=0,\ldots,N-1$,
\[
    \begin{aligned}
        b_\theta(x,\nu_k)
        = \max\Bigl(
            &h_2(x,\nu_k),\\
            &\min\bigl(
                h_1(x,\nu_k),\;
                b_\theta(x^+,\nu_{k+1})
            \bigr)
        \Bigr)
    \end{aligned}
\]
for all $x\in X$, with $x^+$ as defined above. Then
\[
    b_\theta(x,\nu_k)=b^*(x,\nu_k)
    \qquad
    \forall (x,k)\in X\times\{0,\ldots,N\}.
\]
\end{theorem}
 
\begin{proof}
We prove the result by backward induction on $k$.
 
At $k=N$, the terminal condition gives
\[
b_\theta(x,\nu_N)=h_2(x,\nu_N)=b^*(x,\nu_N)
\]
for all $x\in X$.
 
Assume that $b_\theta(x,\nu_{k+1})=b^*(x,\nu_{k+1})$ for all $x\in X$.
Then, at index $k$,
\begin{align*}
    b_\theta(x,\nu_k)
    &= \max\!\Bigl(h_2(x,\nu_k),\;
        \min\!\bigl(h_1(x,\nu_k),\\
    &\qquad\qquad
        b_\theta(F_{\Delta t}(x,\mu_w(x,\nu_k)),\nu_{k+1})
        \bigr)\Bigr)\\
    &= \max\!\Bigl(h_2(x,\nu_k),\;
        \min\!\bigl(h_1(x,\nu_k),\\
    &\qquad\qquad
        b^*(F_{\Delta t}(x,\mu_w(x,\nu_k)),\nu_{k+1})
        \bigr)\Bigr)\\
    &= b^*(x,\nu_k).
\end{align*}
Thus, by induction, $b_\theta=b^*$ for all $k=0,\ldots,N$.
\end{proof}

\begin{assumption}[Sufficient function class]
\label{ass:function-class}
The parametric family $\{b_\theta:\theta\in\Theta\}$ contains the
finite-horizon recursive barrier, i.e.,
$b^*\in\{b_\theta:\theta\in\Theta\}$.
\end{assumption}

\begin{assumption}[Support and forward closure of the data distribution]
\label{ass:support}
Let $\rho_{\mathcal{D}}$ denote the probability distribution from which
the replay-buffer state--clock samples $(x,\nu)$ are drawn, and let
$\operatorname{supp}(\rho_{\mathcal{D}})$ denote its (topological) support.
For every $k=0,\ldots,N-1$, this support is forward-closed under the
fixed bounded policy $\mu_w$, in the sense that
\begin{equation}
\begin{aligned}
& b^*\!\left(
    F_{\Delta t}\!\left(x,\pi_w(x,\nu_k)\right),
    \nu_{k+1}
  \right)
  - b^*(x,\nu_k) \\
&\qquad
  + \alpha\!\left(b^*(x,\nu_k)\right)
  \ge 0 .
\end{aligned}
\label{eq:feasible-actor-cbf}
\end{equation}
\end{assumption}

\begin{assumption}[ Control Barrier Functions]
\label{ass:prop-cbf}
The exact composite barriers are sign-correct, i.e.,
$h_i(x,\nu)\ge 0\iff (x,\nu)\models\varphi_i$ for $i=1,2$.
\end{assumption}

\begin{theorem}
\label{thm:zero-loss}
Under Assumptions~\ref{ass:bounded}, \ref{ass:function-class},
\ref{ass:support}, and~\ref{ass:prop-cbf}, for the finite-horizon case,
suppose the terminal boundary condition and the exact Bellman recursion
hold $\rho_{\mathcal D}$-almost everywhere. If the corresponding
residuals are continuous, then
$b_\theta=b^*$ on $\operatorname{supp}(\rho_{\mathcal D})$.
\end{theorem}

\begin{proof}
By continuity, the terminal condition and exact Bellman recursion hold at
every point of $\operatorname{supp}(\rho_{\mathcal D})$. We now proceed
backward over the clock grid. At the terminal clock value, the two
functions agree wherever $(x,\nu_N)$ belongs to the support. Suppose they
agree at the next clock value on the support. For any support point
$(x,\nu_k)$, the forward-closure assumption places its successor
$(F_{\Delta t}(x,\mu_w(x,\nu_k)),\nu_{k+1})$ in the support, so the exact
Bellman recursions give equality at $(x,\nu_k)$. Induction yields
$b_\theta=b^*$ on $\operatorname{supp}(\rho_{\mathcal D})$.

\end{proof}

\subsection{Forward Invariance and Specification Satisfaction}

\begin{assumption}[CBF-feasible actor]
\label{ass:feasible-actor}
There exists a bounded feedback law $\mu_w$ induced by an actor $\pi_w$ in the actor class such that, for the
finite-horizon recursive barrier $b^*$ generated by this policy,
\begin{equation}
\begin{aligned}
& b^*\!\left(
    F_{\Delta t}\!\left(x,\mu_w(x,\nu_k)\right),
    \nu_{k+1}
  \right)
  - b^*(x,\nu_k) \\
&\qquad
  + \alpha\!\left(b^*(x,\nu_k)\right)
  \ge 0 .
\end{aligned}
\label{eq:feasible-actor-cbf}
\end{equation}
for every $k=0,\ldots,N-1$ and every $x$ satisfying
$b^*(x,\nu_k)\ge0$.
\end{assumption}

\begin{proposition}[Forward invariance under the CBF-induced policy]
\label{prop:invariance}
Under Assumption~\ref{ass:feasible-actor}, suppose $b_\theta=b^*$ is the
finite-horizon recursive barrier generated by $\mathcal{T}$. Then the time-indexed set
\[
    \mathcal{S}_k
    \coloneqq
    \bigl\{x\in X : b^*(x,\nu_k)\ge 0\bigr\}
\]
is forward invariant under $\mu_w$, i.e.,
\[
    x_k\in\mathcal{S}_k
    \;\implies\;
    x_{k+1}
    =F_{\Delta t}\!\bigl(x_k,\mu_w(x_k,\nu_k)\bigr)
    \in\mathcal{S}_{k+1}.
\]
\end{proposition}

\begin{proof}
By the feasibility condition~\eqref{eq:feasible-actor-cbf} at any
$x_k\in\mathcal{S}_k$, the
control $u^*=\mu_w(x_k,\nu_k)$ satisfies
\[
    b^*\!\bigl(F_{\Delta t}(x_k,u^*),\nu_{k+1}\bigr)
    - b^*(x_k,\nu_k)
    + \alpha\!\bigl(b^*(x_k,\nu_k)\bigr)
    \ge 0.
\]
Equivalently,
\[
    b^*\!\bigl(F_{\Delta t}(x_k,u^*),\nu_{k+1}\bigr)
    \ge
    b^*(x_k,\nu_k)-\alpha\!\bigl(b^*(x_k,\nu_k)\bigr).
\]
Since $x_k\in\mathcal{S}_k$, we have $b^*(x_k,\nu_k)\ge 0$. Moreover,
$0\le \alpha(s)\le s$ for all $s\ge 0$. Therefore,
\[
    b^*(x_k,\nu_k)-\alpha\!\bigl(b^*(x_k,\nu_k)\bigr)\ge 0.
\]
Hence,
\[
    b^*(x_{k+1},\nu_{k+1})\ge 0,
\]
which implies $x_{k+1}\in\mathcal{S}_{k+1}$.
\end{proof}

\begin{corollary}[Specification satisfaction]
\label{cor:spec}
Under the conditions of Proposition~\ref{prop:invariance}, if
$b^*(x_0,0)\ge 0$, then the trajectory $\{x_k\}_{k=0}^N$ generated by
$\mu_w$ satisfies $\varphi_1\untilOp\varphi_2$.
\end{corollary}

\begin{proof}
We proceed by induction on $k$ using the backward-recursion equation
$b^*(x_k,\nu_k)=\mathcal{T}_{\nu_k}^{\mu_w}[b^*](x_k)$ and
Proposition~\ref{prop:invariance}.

Since $b^*(x_0,0)\ge 0$, we have $x_0\in\mathcal{S}_0$, and by
Proposition~\ref{prop:invariance}, $x_k\in\mathcal{S}_k$ for all
$k\in\{0,\ldots,N\}$.

At each sampling index $k<N$, expanding the recursion gives:
\begin{multline}
    b^*(x_k,\nu_k)
    = \max\!\Bigl(h_2(x_k,\nu_k),\,\\
        \min\!\bigl(h_1(x_k,\nu_k),\,
            b^*(x_{k+1},\nu_{k+1})\bigr)\Bigr)
    \ge 0.
\end{multline}

By the base case~\eqref{eq:base-case-bc} of Lemma~\ref{lem:finite-horizon-recursion},
$b^*(x_N,\nu_N)=h_2(x_N,\nu_N)$, and since
$x_N\in\mathcal{S}_{N}$ this gives $h_2(x_N,\nu_N)\ge 0$; hence the
set $\{k\in\{0,\ldots,N\}:h_2(x_k,\nu_k)\ge 0\}$ is nonempty.
Let
\[
    \tau \;\coloneqq\; \min\bigl\{k\in\{0,\ldots,N\} : h_2(x_k,\nu_k)\ge 0\bigr\}
\]
be the \emph{earliest} index at which $\varphi_2$ is satisfied. By
Assumption~\ref{ass:prop-cbf}, $x_\tau\models\varphi_2$.

It remains to show $x_k\models\varphi_1$ for every $k<\tau$. Fix such
a $k$. By minimality of $\tau$, $h_2(x_k,\nu_k)<0$, so
$\max(a,b)\ge 0$ at that $k$ forces the second argument to be
nonnegative:
\[
    \min\bigl(h_1(x_k,\nu_k),\,b^*(x_{k+1},\nu_{k+1})\bigr)\ge 0,
\]
which in particular requires $h_1(x_k,\nu_k)\ge 0$, i.e.,
$x_k\models\varphi_1$. Since $k<\tau$ was arbitrary, this holds for
every $k\in\{0,\ldots,\tau-1\}$.

Thus $x_k\models\varphi_1$ for all $k<\tau$ and
$x_\tau\models\varphi_2$ at the earliest such $\tau\le N$. This is
precisely the semantics of
$\varphi_1\untilOp\varphi_2$.
\normalcolor
\end{proof}

\section{Training and Disjunction Pseudocode}
\label{app:pseudocode}

The complete training and disjunction procedures corresponding to the
main-text formulation are summarized in Algorithms~\ref{alg:accbf}--\ref{alg:or-train}.
The notation follows the main text: $h_1,h_2$ denote exact logical
predicate barriers, while $\widetilde h_1,\widetilde h_2$ denote their
smooth training approximations; $\pi_w$ is the raw actor network and
$\mu_w$ is the bounded feedback law.


\begin{algorithm}[t]
\caption{Actor--Critic Neural CBF Training for a Bounded-Until MITL Task}
\label{alg:accbf}
\begin{algorithmic}[1]
\Require MITL formula
         $\varphi_1\,\untilOp[{[0,T]}]\,\varphi_2$;
         smooth training barriers
         $\widetilde h_1,\widetilde h_2$;
         dynamics $F_{\Delta t}$ and clock step $\Delta t$;
         control bound $u_{\max}$;
         CBF slope $\gamma_d$ and margin $\delta_d$;
         smoothing parameter $\beta$;
         critic-loss weights
         $\lambda_{\mathrm{init}},\lambda_{\mathrm{boundary}},
          \lambda_{\mathrm{safe}},\lambda_{\mathrm{unsafe}}$;
         initialization margin $\varepsilon_0$;
         learning rates $\eta_\theta,\eta_w$;
         critic-only warmup $K_{\mathrm{warm}}$;
         total episodes $N_{\mathrm{ep}}$;
         exploration schedule $\sigma(\mathrm{ep})$.
\State Initialize critic $b_\theta$, actor $\pi_w$, and replay buffer
       $\mathcal D\gets\emptyset$.
\State Define
       $\mu_w(x,\nu)\gets
       u_{\max}\odot\tanh\!\bigl(\pi_w(x,\nu)\bigr)$.
\For{$\mathrm{ep}=1,\ldots,N_{\mathrm{ep}}$}
    \State Sample an initial augmented state $(x_0,0)$.
    \State $\tau\gets
           \Call{CollectEpisode}{\pi_w,(x_0,0),\sigma(\mathrm{ep})}$.
    \State $\mathcal D\gets\mathcal D\cup\tau$.
    \State Sample a stratified minibatch $\mathcal B$ from $\mathcal D$.
           \Comment{$\approx20\%$ success, $20\%$ failure,
           $10\%$ nonterminal initial; remainder from replay}
    \State $\Call{CriticUpdate}{\mathcal B,b_\theta}$.
           \Comment{Minimize $\mathcal L_{\mathrm{critic}}$,
           Eq.~\eqref{eq:critic-loss}}
    \If{$\mathrm{ep}>K_{\mathrm{warm}}$}
        \State $\Call{ActorUpdate}{\mathcal B,\pi_w,b_\theta}$.
               \Comment{Minimize $\mathcal L_{\mathrm{actor}}$,
               Eq.~\eqref{eq:actor-loss-discrete}}
    \EndIf
\EndFor
\State \Return $(b_\theta,\pi_w)$.
\end{algorithmic}
\end{algorithm}

\begin{algorithm}[t]
\caption{\textsc{CollectEpisode}: rollout with hard-predicate termination}
\label{alg:rollout}
\begin{algorithmic}[1]
\Require actor $\pi_w$; initial augmented state $(x_0,0)$;
         exploration standard deviation $\sigma$;
         horizon $K_{\max}$.
\State $\tau\gets[\,]$, $(x,\nu)\gets(x_0,0)$, $k\gets0$,
       $\mathrm{done}\gets\mathrm{False}$.
\While{\textbf{not} $\mathrm{done}$ \textbf{and} $k<K_{\max}$}
    \State $\widehat u\gets
           \pi_w(x,\nu)+\sigma\varepsilon$,
           \quad $\varepsilon\sim\mathcal N(0,I)$.
           \Comment{Pre-$\tanh$ exploration noise}
    \State $u\gets u_{\max}\odot\tanh(\widehat u)$.
    \State Evaluate
           $\widetilde h_1\gets\widetilde h_1(x,\nu)$ and
           $\widetilde h_2\gets\widetilde h_2(x,\nu)$.
    \State $(\varphi_{1,k},\varphi_{2,k})\gets
           \textsc{HardPredicates}(x,\nu)$.
    \State $\mathrm{terminal}\gets
           \begin{cases}
             +1, & \varphi_{2,k}=\mathrm{True},\\
             -1, & \varphi_{1,k}=\mathrm{False},\\
              0, & \text{otherwise}.
           \end{cases}$
           \Comment{$+1$: success; $-1$: failure; $0$: nonterminal}
    \If{$\mathrm{terminal}\neq0$}
        \State $\mathrm{done}\gets\mathrm{True}$.
    \EndIf
    \State $(x^+,\nu^+)\gets
           \begin{cases}
           (F_{\Delta t}(x,u),\,\nu+\Delta t),
               & \text{if not done},\\
           (x,\nu), & \text{if done}.
           \end{cases}$
           \Comment{Freeze terminal transition}
    \State Append
           $\bigl((x,\nu),u,(x^+,\nu^+),
           \widetilde h_1,\widetilde h_2,\mathrm{terminal}\bigr)$
           to $\tau$.
    \State $(x,\nu)\gets(x^+,\nu^+)$; $k\gets k+1$.
\EndWhile
\State \Return $\tau$.
\end{algorithmic}
\end{algorithm}

\begin{algorithm}[t]
\caption{\textsc{CriticUpdate}: recursive Until-barrier regression}
\label{alg:critic}
\begin{algorithmic}[1]
\Require minibatch
$\mathcal B=
\{\zeta^n\}_{n=1}^{N_{\mathcal B}}$ with
$N_{\mathcal B}=|\mathcal B|$ and
\[
\zeta^n=
(x_k^n,\nu_k^n,u_k^n,x_{k+1}^n,\nu_{k+1}^n,
 \widetilde h_{1,k}^n,\widetilde h_{2,k}^n,
 \mathrm{terminal}^n);
\]
critic $b_\theta$; margin $\varepsilon_0>0$;
weights
$\lambda_{\mathrm{init}},\lambda_{\mathrm{boundary}},
 \lambda_{\mathrm{safe}},\lambda_{\mathrm{unsafe}}$.
\Statex \textit{// Recursive Bellman target}
\For{$n=1,\ldots,N_{\mathcal B}$}
    \State $\bar b_{k+1}^n\gets
           \operatorname{sg}\!\left(
           b_\theta(x_{k+1}^n,\nu_{k+1}^n)\right)$.
    \State $\widehat b^n\gets
           \mathsf{smax}_\beta\!\left(
           \widetilde h_{2,k}^n,\,
           \mathsf{smin}_\beta\!\left(
           \widetilde h_{1,k}^n,\bar b_{k+1}^n\right)\right)$.
           \Comment{Eq.~\eqref{eq:bellman-target-smooth}}
    \If{$\widetilde h_{2,k}^n>0$}
        \State $\widehat b^n\gets\widetilde h_{2,k}^n$.
               \Comment{Terminal-predicate freeze}
    \EndIf
\EndFor

\Statex \textit{// Critic losses}
\State $\mathcal L_{\mathrm{Bellman}}\gets
       \dfrac{1}{N_{\mathcal B}}
       \displaystyle\sum_{n=1}^{N_{\mathcal B}}
       \left(b_\theta(x_k^n,\nu_k^n)-\widehat b^n\right)^2$.
       \Comment{Eq.~\eqref{eq:critic-td}}

\State $\mathcal B_0\gets
       \{n:\nu_k^n=0\ \text{and the hard continuation predicate holds}\}$.
\State $\mathcal L_{\mathrm{init}}\gets
       \dfrac{\lambda_{\mathrm{init}}}{|\mathcal B_0|}
       \displaystyle\sum_{n\in\mathcal B_0}
       \max\!\left(0,\varepsilon_0-b_\theta(x_k^n,0)\right)$.
       \Comment{Set to zero if $\mathcal B_0=\emptyset$}

\State $\mathcal I_{\overline T}\gets
       \{n:\nu_k^n=\overline T\}$.
\State $b_{\mathrm{bd}}^n\gets
       \widetilde h_2(x_k^n,\overline T)$
       for $n\in\mathcal I_{\overline T}$.
\State $\mathcal L_{\mathrm{boundary}}\gets
       \dfrac{\lambda_{\mathrm{boundary}}}{|\mathcal I_{\overline T}|}
       \displaystyle\sum_{n\in\mathcal I_{\overline T}}
       \left|b_\theta(x_k^n,\nu_k^n)-b_{\mathrm{bd}}^n\right|$.
       \Comment{Set to zero if $\mathcal I_{\overline T}=\emptyset$}

\State $\mathcal B_+\gets
       \{n:\mathrm{terminal}^n=1\}$,\quad
       $\mathcal B_-\gets
       \{n:\mathrm{terminal}^n=-1\}$.
\State $\mathcal L_{\mathrm{label}}\gets
       \dfrac{\lambda_{\mathrm{safe}}}{|\mathcal B_+|}
       \displaystyle\sum_{n\in\mathcal B_+}
       \max\!\left(0,-b_\theta(x_k^n,\nu_k^n)\right)$
\Statex \hspace{4em}
       $+\dfrac{\lambda_{\mathrm{unsafe}}}{|\mathcal B_-|}
       \displaystyle\sum_{n\in\mathcal B_-}
       \max\!\left(0,b_\theta(x_k^n,\nu_k^n)\right)$.
       \Comment{Empty-set contribution is zero}

\State $\mathcal L_{\mathrm{critic}}\gets
       \mathcal L_{\mathrm{Bellman}}
       +\mathcal L_{\mathrm{boundary}}
       +\mathcal L_{\mathrm{init}}
       +\mathcal L_{\mathrm{label}}$.
       \Comment{Eq.~\eqref{eq:critic-loss}}
\State $\theta\gets
       \theta-\eta_\theta\nabla_\theta
       \mathcal L_{\mathrm{critic}}$.
       \Comment{Adam with gradient clipping}
\State \Return $\mathcal L_{\mathrm{critic}}$.
\end{algorithmic}
\end{algorithm}

\begin{algorithm}[t]
\caption{\textsc{ActorUpdate}: discrete-time CBF enforcement}
\label{alg:actor}
\begin{algorithmic}[1]
\Require minibatch $\mathcal B=\{\zeta^n\}_{n=1}^{N_{\mathcal B}}$;
         actor $\pi_w$; frozen critic $b_\theta$;
         CBF slope $\gamma_d$ and margin $\delta_d>0$.
\State Freeze critic parameters $\theta$.
\State $\mathcal I_{\mathrm{act}}\gets
       \{n\in\{1,\ldots,N_{\mathcal B}\}:
       \mathrm{terminal}^n=0\}$.
\ForAll{$n\in\mathcal I_{\mathrm{act}}$}
    \State $u_k^n\gets
           \mu_w(x_k^n,\nu_k^n)
           =
           u_{\max}\odot
           \tanh\!\bigl(\pi_w(x_k^n,\nu_k^n)\bigr)$.
    \State $(x_{k+1}^n,\nu_{k+1}^n)\gets
           \bigl(F_{\Delta t}(x_k^n,u_k^n),
           \nu_k^n+\Delta t\bigr)$.
           \Comment{One-step rollout under the current actor}
    \State $r_d^n\gets
           b_\theta(x_{k+1}^n,\nu_{k+1}^n)
           -(1-\gamma_d)b_\theta(x_k^n,\nu_k^n)$.
           \Comment{Eq.~\eqref{eq:discrete-cbf-residual}}
\EndFor
\State $\mathcal L_{\mathrm{dec}}\gets
       \dfrac{1}{|\mathcal I_{\mathrm{act}}|}
       \displaystyle\sum_{n\in\mathcal I_{\mathrm{act}}}
       \max\!\left(0,\delta_d-r_d^n\right)$.
       \Comment{Set to zero if $\mathcal I_{\mathrm{act}}=\emptyset$}
\State $\mathcal L_{\mathrm{actor}}\gets
       \mathcal L_{\mathrm{dec}}$.
       \Comment{Eq.~\eqref{eq:actor-loss-discrete}}
\State $w\gets
       w-\eta_w\nabla_w\mathcal L_{\mathrm{actor}}$.
       \Comment{Gradients flow through $F_{\Delta t}$ and frozen $b_\theta$}
\State Unfreeze critic parameters $\theta$.
\State \Return $\mathcal L_{\mathrm{actor}}$.
\end{algorithmic}
\end{algorithm}


\begin{algorithm}[t]
\caption{\textsc{Disjunction}: MITL disjunction policy selection}
\label{alg:or-manager}
\begin{algorithmic}[1]
\Require Per-branch actor--critic pairs
         $\{(\pi_{w_i},b_{\theta_i})\}_{i=1}^{M}$;
         hard predicates
         $\{(\varphi_1^{(i)},\varphi_2^{(i)})\}_{i=1}^{M}$;
         control bound $u_{\max}$;
         smoothing parameter $\beta$;
         initial augmented state $(x_0,0)$;
         horizon $K_{\max}$.
\Ensure status
        $\in\{\textsc{accept},\textsc{reject},\textsc{active}\}$;
        winning branch $i^\star$; trajectory $\tau$.
\State Define
       $\mu_{w_i}(x,\nu)\gets
       u_{\max}\odot\tanh\!\bigl(\pi_{w_i}(x,\nu)\bigr)$
       for each branch $i$.
\State Initialize $m_i\gets\textsc{active}$ for all $i$;
       $(x,\nu)\gets(x_0,0)$; $\tau\gets[\,]$; $k\gets0$.
\While{$k<K_{\max}$}
    \Statex \textit{// Update branch modes using hard predicates}
    \For{$i=1,\ldots,M$ \textbf{with} $m_i=\textsc{active}$}
        \State $(\varphi_{1,k}^{(i)},\varphi_{2,k}^{(i)})
               \gets\textsc{HardPredicates}^{(i)}(x,\nu)$.
        \If{$\varphi_{2,k}^{(i)}=\mathrm{True}$}
            \State $m_i\gets\textsc{accept}$.
        \ElsIf{$\varphi_{1,k}^{(i)}=\mathrm{False}$}
            \State $m_i\gets\textsc{reject}$.
        \EndIf
    \EndFor

    \Statex \textit{// Evaluate branch critics and aggregate OR critic}
    \State $b_i\gets b_{\theta_i}(x,\nu)$ for $i=1,\ldots,M$.
    \State $b_\Phi\gets
           \mathsf{smax}_\beta(b_1,\ldots,b_M)$.
           \Comment{Eq.~\eqref{eq:or-critic}}

    \Statex \textit{// Absorbing conditions}
    \If{$\exists i:m_i=\textsc{accept}$}
        \State $i^\star\gets\min\{i:m_i=\textsc{accept}\}$.
        \State \Return $(\textsc{accept},i^\star,\tau)$.
    \EndIf
    \If{$m_i=\textsc{reject}$ for all $i$}
        \State \Return $(\textsc{reject},\varnothing,\tau)$.
    \EndIf

    \Statex \textit{// Greedy selection among active branches}
    \State $\mathcal A(x,\nu)\gets
           \{i:m_i=\textsc{active}\}$.
    \State $i^\star\gets
           \arg\max_{i\in\mathcal A(x,\nu)}
           b_{\theta_i}(x,\nu)$.
           \Comment{Eq.~\eqref{eq:or-selection}}
    \State $u\gets\mu_{w_{i^\star}}(x,\nu)$.

    \Statex \textit{// Propagate one step}
    \State $(x^+,\nu^+)\gets
           \bigl(F_{\Delta t}(x,u),\nu+\Delta t\bigr)$.
    \State Append
           $\bigl((x,\nu),u,(x^+,\nu^+),i^\star,
           b_1,\ldots,b_M,b_\Phi\bigr)$ to $\tau$.
    \State $(x,\nu)\gets(x^+,\nu^+)$; $k\gets k+1$.
\EndWhile
\State \Return $(\textsc{reject},\varnothing,\tau)$.
       \Comment{Horizon exhausted without acceptance}
\end{algorithmic}
\end{algorithm}

\begin{algorithm}[t]
\caption{\textsc{DisjunctionTrain}: independent branch training}
\label{alg:or-train}
\begin{algorithmic}[1]
\Require Disjunctive specification
         \[
         \Phi=
         \bigvee_{i=1}^{M}
         \left(
         \varphi_1^{(i)}
         \untilOp[{[0,T_i]}]
         \varphi_2^{(i)}
         \right);
         \]
         per-branch smooth training barriers
         $\widetilde h_{1,i},\widetilde h_{2,i}$;
         training hyperparameters from Alg.~\ref{alg:accbf}.
\State Initialize
       $(b_{\theta_i},\pi_{w_i},\mathcal D_i)$
       independently for $i=1,\ldots,M$,
       with $\mathcal D_i\gets\emptyset$.
\For{$\mathrm{ep}=1,\ldots,N_{\mathrm{ep}}$}
    \State Sample a shared initial augmented state $(x_0,0)$.
    \For{$i=1,\ldots,M$}
        \State $\tau_i\gets
               \Call{CollectEpisode}
               {\pi_{w_i},(x_0,0),\sigma(\mathrm{ep})}$.
               \Comment{Branch-$i$ predicates/barriers are used}
        \State $\mathcal D_i\gets\mathcal D_i\cup\tau_i$.
    \EndFor
    \For{$i=1,\ldots,M$}
        \State Sample a stratified minibatch
               $\mathcal B_i$ from $\mathcal D_i$.
        \State $\Call{CriticUpdate}{\mathcal B_i,b_{\theta_i}}$.
        \If{$\mathrm{ep}>K_{\mathrm{warm}}$}
            \State $\Call{ActorUpdate}
                   {\mathcal B_i,\pi_{w_i},b_{\theta_i}}$.
        \EndIf
    \EndFor
\EndFor
\State \Return
       $\{(b_{\theta_i},\pi_{w_i})\}_{i=1}^{M}$.
\end{algorithmic}
\end{algorithm}

\clearpage
\bibliographystyle{IEEEtran}
\bibliography{references}

\end{document}